\documentclass[conference]{ieeeconf}
\usepackage{cite}
\usepackage{amsmath,amssymb,amsfonts}
\usepackage{graphicx}
\usepackage{subcaption}
\usepackage{booktabs}
\usepackage{multirow}
\usepackage{tabularx}
\usepackage{array}
\begin{document}

\title{Language-guided Ergodic Control for Precise Search Specifications\\
}

\author{Emma Brown, Ahalya Prabhakar}

\maketitle

\begin{abstract}
Language has shown great success in specifying robot behavior in tasks with discrete goals. However, connecting language-based commands directly into control-theoretic search methods, e.g., ergodic control, is still an open question. In this work, we explore how language can specify continuous control inputs that capture both regions of interest and search intensities, e.g., ``search the left area narrowly''.
We propose an approach that learns a mapping from language-based commands into target distributions for precise search specifications used within ergodic control.
The proposed language-conditioned embedding control approach aligns textual descriptions with spatial density representations, capturing both directional and relative search preferences within a shared latent space.
The output target specifications integrate directly with an ergodic controller to generate search trajectories. We evaluate the approach in simulation across 2D coverage tasks, comparing learned and manually defined distributions and testing generalization to novel compositional language instructions. Results demonstrate that the approach successfully translates language commands into continuous spatial distributions that produce exploration behavior consistent with specified search priorities.
\end{abstract}
\section{Introduction}

Autonomous exploration and search require robots to balance broad environmental coverage with focused exploration of high-interest regions. Ergodic control provides a principled framework for balancing these objectives by generating trajectories whose spatial statistics match a prescribed target distribution, thereby allocating exploration effort according to the information density of the environment \cite{Mathew2011, Miller2016}.
Recent work has extended ergodic control to human-guided exploration, allowing users to shape target distributions through physical movement demonstrations \cite{Sun2025, Shetty2022} and spatial interfaces such as touch-based inputs \cite{PrabhakarErgodicSpecifications, DiazMercado2015}. While intuitive, these approaches require users to explicitly demonstrate the desired behavior or interact with spatial representations. Natural language offers a more accessible alternative for specifying spatial intent without directly constructing a target distribution. Despite the growing use of language for robot task specification, its integration with ergodic control remains largely unexplored.

\begin{figure}[htbp]
    \centering
    \includegraphics[width=\linewidth]
    {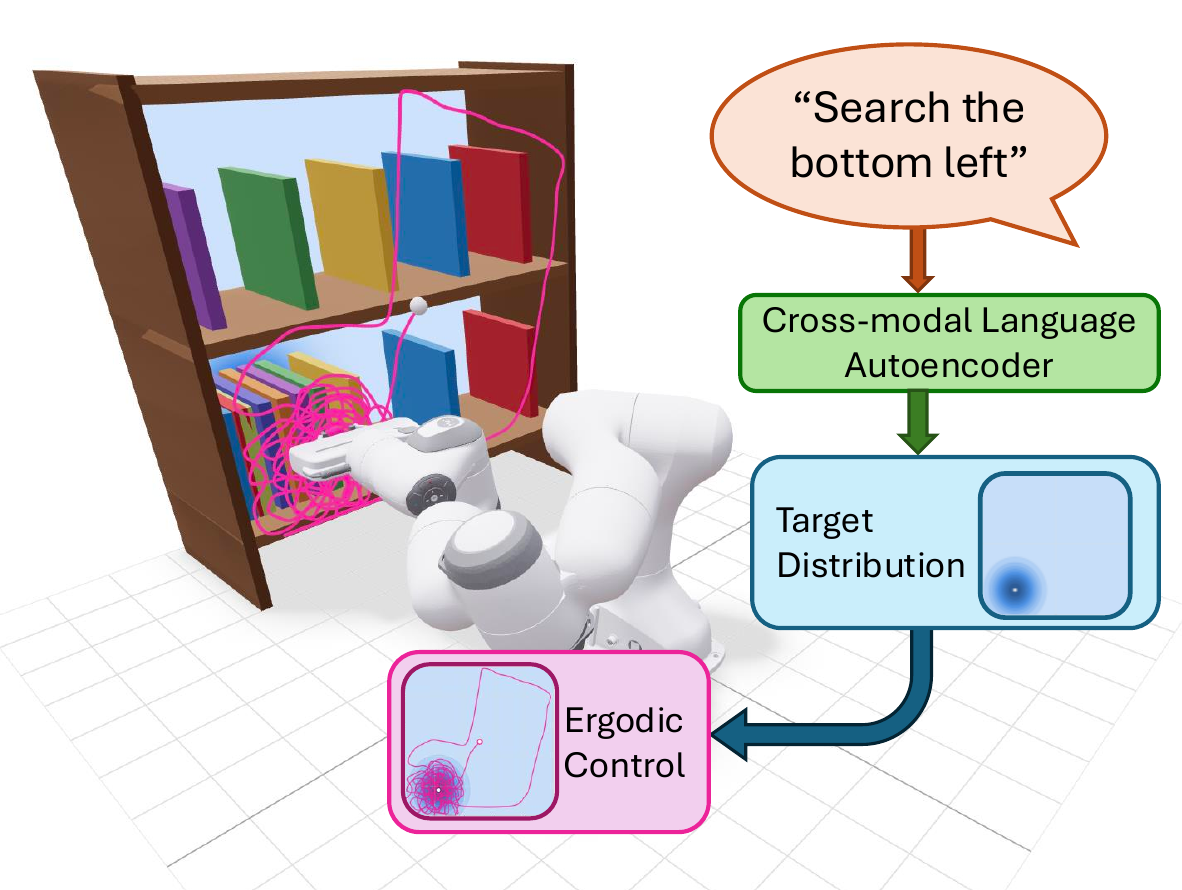}
    \caption{Overview of the proposed end-to-end language-to-action control pipeline. Natural-language commands are grounded into spatial distributions representing human search intent, which are used by an ergodic controller to generate exploration trajectories.}
    \label{fig:overview}
    \vspace{-5mm}
\end{figure}

Natural-language grounding has been extensively studied in robotics, particularly for vision-language navigation and instruction-following \cite{Duvallet2013, Radford2021}. However, these approaches typically ground language to discrete goals, objects, or action sequences whereas search and exploration often require specifying spatial preferences over regions. For example, “search the area around the right” describes a region in which exploration should be concentrated, while “search the bottom-left and upper-right regions” specifies multiple areas of interest. Spatial distributions provide a natural intermediate representation between language and robot motion, specifying where exploration should be allocated while preserving the global coverage properties of ergodic control.

Mapping language to spatial distributions presents a cross-modal correspondence problem because linguistic and spatial objectives have fundamentally different representations, and equivalent spatial intent can be expressed through diverse language. A shared representation is therefore needed to capture the correspondence between linguistic intent and continuous spatial objectives.

In this work, we develop a language-guided ergodic exploration approach that grounds natural-language commands into continuous spatial distributions for search tasks. We learn a shared latent representation between language and spatial distributions using a cross-modal model, enabling language to be translated into task-relevant target distributions. These distributions are subsequently provided to an ergodic controller to generate trajectories that allocate exploratory effort according to the specified intent while maintaining broader environmental coverage. We further support compositional multi-region specifications, allowing a single command to identify multiple areas of interest.

The main contributions of this work are:
\begin{itemize}
    \item \textbf{Language-guided ergodic exploration} that maps natural-language commands to continuous target distributions for controlling autonomous search behavior.

    \item \textbf{Shared cross-modal representation} that captures the correspondence between linguistic descriptions and spatial exploration objectives, enabling language-to-distribution translation.

    \item \textbf{Compositional multi-region search} that enables natural-language commands to specify multiple spatial regions of interest within a single exploration objective.
\end{itemize}

\section{Related Work}

\subsection{Ergodic Exploration and Target Distribution Specification}
Ergodic control has been applied to autonomous exploration and search tasks where trajectories are guided by spatial distributions that specify where exploratory effort should be allocated. Recent work has explored deriving exploration objectives from external observations \cite{Wittemyer2023, Lanca2025, Coffin2022, PrabhakarAutonomousVisualRendering, Low2022, Sahai2017} and human inputs \cite{Shetty2022, Sun2025, PrabhakarErgodicSpecifications, DiazMercado2015}.
Natural language offers an alternative mechanism where higher-level spatial intent is specified without requiring users to construct or manipulate the underlying spatial representation directly. However, translating language descriptions into exploration objectives for ergodic control has received limited attention.

\subsection{Language Grounding for Spatial Robot Objectives}
Natural language grounding enables users to communicate high-level objectives and task intent to robots. In language-guided navigation and manipulation, existing approaches typically ground linguistic instructions to objects, locations, actions or other discrete targets using learned language and perceptual representations \cite{Nwankwo2019, Sharma2023, Vanzo2020}. More recent work has explored probabilistic spatial representations of linguistic intent \cite{Sitdhipol2025,Huang2025}. Cross-modal representation learning has further enabled language to be aligned with other modalities through shared latent spaces and contrastive objectives \cite{Radford2021}. Tejwani et al. \cite{Tejwani2025} learn bidirectional translation between natural language and force trajectories using geometric contrastive alignment with reconstruction and translation losses.

Despite these advances, existing approaches in robotic exploration primarily ground language to discrete or object-centric representations \cite{Sitdhipol2025}, or to task-specific trajectories \cite{Huang2025}, rather than continuous spatial distributions that encode how exploration effort should be allocated throughout an environment. This distinction is particularly relevant to ergodic exploration, where task objectives are naturally represented as spatial distributions. We address this gap by learning a shared representation between natural language and continuous spatial distributions, enabling linguistic descriptions to directly specify task-relevant exploration objectives for ergodic control, including compositional multi-region search.

\section{Preliminaries}

\subsection{Cross-modal representation learning}
Cross-modal representation learning maps heterogeneous modalities into a shared latent space in which semantically corresponding inputs have related representations \cite{Hadsell2006}.
Given two modalities, such as natural language and spatial distributions, modality-specific encoders $E_l(\cdot)$ and $E_s(\cdot)$ map their inputs to latent representations,
\begin{equation}
\mathbf{z}_l = E_l(\mathbf{l}), \qquad
\mathbf{z}_s = E_s(\boldsymbol{\phi}),
\end{equation}
where $\mathbf{l}$ denotes a language input and $\boldsymbol{\phi}$ denotes a spatial distribution. The shared representation enables correspondence between modalities and provides a basis for cross-modal translation.

Contrastive alignment is commonly used to learn cross-modal correspondence by bringing representations of corresponding paired samples closer while separating non-corresponding pairs \cite{Hadsell2006}. Reconstruction and translation objectives can additionally constrain the latent representation to preserve information required to recover the input modality \cite{Tejwani2025}. Together, alignment and reconstruction provide a basis for learning shared representations that support both semantic correspondence and cross-modal translation.

\subsection{Ergodic Control}
\label{sec:ergodic_control}

Our framework translates natural-language commands into spatial probability distributions that specify where and how extensively a robot should explore. Ergodic control provides a natural mechanism for converting these distributions into continuous robot trajectories by allocating exploration effort according to the specified spatial information density. We therefore briefly introduce the ergodic control formulation used as the downstream controller in this work.

Ergodic control generates trajectories whose spatial statistics match a target information distribution, allocating greater visitation to regions of higher information density. Let $\mathcal{W}\subset\mathbb{R}^d$ denote the workspace and $\phi:\mathcal{W}\rightarrow\mathbb{R}^+$ a normalized target distribution satisfying
\begin{equation}
\int_{\mathcal{W}}\phi(\mathbf{q})d\mathbf{q}=1.
\end{equation}
For a trajectory $\mathbf{x}(t)$ over $t\in[0,T]$, the time-averaged occupation measure is
\begin{equation}
p_{\mathbf{x}}(\mathbf{q})
=
\frac{1}{T}\int_0^T
\delta(\mathbf{q}-\mathbf{x}(t))dt,
\end{equation}
where $\delta(\cdot)$ is the Dirac delta function. A trajectory is ergodic with respect to $\phi$ as its occupation measure converges to the target distribution:
\begin{equation}
\lim_{T\rightarrow\infty}p_{\mathbf{x}}(\mathbf{q})=\phi(\mathbf{q}).
\end{equation}

To quantify this discrepancy, the target distribution and trajectory statistics are projected onto basis functions $F(\mathbf{q})=[f_1(\mathbf{q}),\ldots,f_K(\mathbf{q})]^\top$, with coefficients
\begin{equation}
\boldsymbol{\phi}
=
\int_{\mathcal{W}}\phi(\mathbf{q})F(\mathbf{q})d\mathbf{q},
\qquad
\mathbf{c}
=
\frac{1}{T}\int_0^T F(\mathbf{x}(t))dt.
\end{equation}
The ergodic metric is then
\begin{equation}
\mathcal{E}(\mathbf{x})
=
\left|
\mathbf{c}-\boldsymbol{\phi}
\right|_{\Lambda}^{2}.
\end{equation}
Following the Spectral Multiscale Coverage (SMC) formulation \cite{Mathew2011}, we use a Fourier basis weighted by
\begin{equation}
\Lambda_k =
\frac{1}{(1+|\mathbf{k}|^2)^s},
\end{equation}
which emphasizes discrepancies at larger spatial scales.

For first-order dynamics $\dot{\mathbf{x}}(t)=\mathbf{u}(t)$, SMC minimizes the ergodic metric using the feedback direction
\begin{equation}
\mathbf{B}(t)
=
\sum_{k=1}^{K}
\Lambda_k
\left(c_k(t)-\phi_k\right)
\nabla f_k(\mathbf{x}(t)),
\end{equation}
with control input
\begin{equation}
\mathbf{u}(t)
=
-u_{\max}
\frac{\mathbf{B}(t)}
{|\mathbf{B}(t)|_2}.
\end{equation}
This drives the robot toward regions underrepresented relative to $\phi$, enabling a user-specified spatial distribution to directly define the exploration objective. We next describe our approach for generating this distribution from natural-language input.

\section{Methods}
In the following section, we present our methodology, outlining the semantic embedding generation and model architecture, followed by the dataset construction, optimization, and final integrated pipeline with robot control.

\subsection{Problem Formulation and Pipeline}

Given a natural language command $\mathbf{l}$, our objective is to generate a continuous spatial distribution $\phi(\mathbf{q})$ describing the desired allocation of exploration effort. The proposed pipeline maps the language command through a fixed semantic encoder and learned cross-modal representation model to obtain the parameters of a spatial distribution,
\begin{equation}
\boldsymbol{\theta}
=
D_s\!\left(E_l\!\left(E_{\mathrm{SBERT}}(\mathbf{l})\right)\right).
\end{equation}
The resulting parameters define the target distribution $\phi(\mathbf{q};\boldsymbol{\theta})$, which is provided to the ergodic controller to generate an exploration trajectory. The model is trained using paired language--distribution samples with reconstruction, cross-modal translation, and contrastive alignment objectives.

\subsection{Modality Representations}

\subsubsection{Language}

We use the pretrained \texttt{all-mpnet-base-v2} Sentence-BERT (SBERT) model as a fixed semantic encoder \cite{SBERT}. Given a natural language command $\mathbf{l}$, SBERT produces a 768-dimensional sentence embedding,
\begin{equation}
\mathbf{x}_L = E_{\mathrm{SBERT}}(\mathbf{l})\in\mathbb{R}^{768},
\end{equation}
which is subsequently mapped into the shared latent space by the learned language encoder.

\subsubsection{Spatial Distribution}

Spatial objectives are represented parametrically using Gaussian mixture distributions.
For a unimodal Gaussian, the spatial representation is
\begin{equation}
\mathbf{x}_S =
[\mu_x,\mu_y,\sigma_x,\sigma_y,w]^\top,
\end{equation}
with the constraints $\sigma_x=\sigma_y$ and $w=1$.

For the bimodal representation,
\begin{equation}
\mathbf{x}_S =
[\mu_{x,1},\mu_{y,1},\sigma_1,w_1,
\mu_{x,2},\mu_{y,2},\sigma_2,w_2]^\top,
\end{equation}
with isotropic components and $\sum_k w_k=1$. This parameterization provides a compact representation of both unimodal and multi-region spatial objectives.

\subsection{Model Architecture}

\begin{figure}[tbhp]
    \centering
    \includegraphics[width=\linewidth]{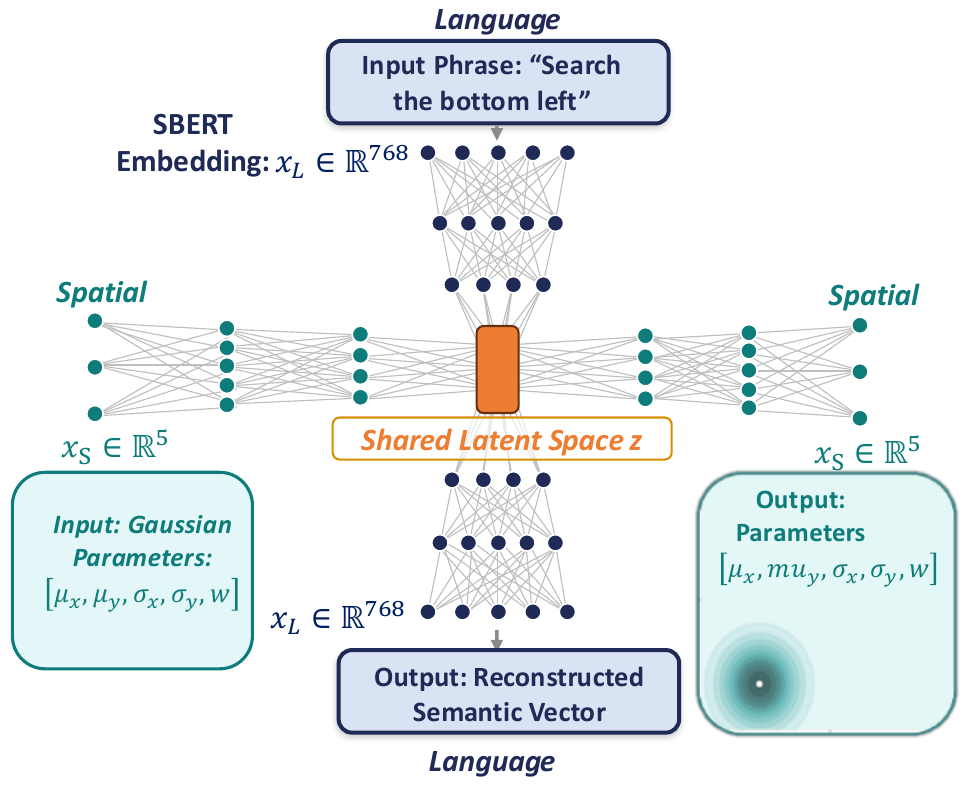}
    \caption{Cross-modal language-spatial architecture with modality-specific encoders, a shared latent space, and spatial reconstruction and language-to-spatial translation pathways.}
    \label{fig:model_architecture}
\end{figure}

Fig.~\ref{fig:model_architecture} displays the a dual-encoder/decoder architecture with a shared latent space, trained for spatial reconstruction and language-to-spatial translation. The language and spatial inputs were encoded independently to the shared latent space ($z \in \mathbb{R}^{16}$) using multilayer perceptrons (MLPs). Each encoder comprised linear transformations with ReLU nonlinearities, with layer dimensions: $d_{\mathrm{in}}\rightarrow512\rightarrow128\rightarrow16$, where $d_{\mathrm{in}}$ denotes the dimensionality of the respective input. The language encoder dimensions were selected based on architectures reported in prior work \cite{Tejwani2025}. The spatial encoder mirrored these layer dimensions to maintain architectural symmetry between the modalities. Decoder networks then reconstructed the respective outputs by expanding the latent representation through corresponding MLP layers.

\subsection{Dataset Construction}

The workspace was represented as a normalized \(2\mathrm{D}\) grid with origin \((0,0)\) at the bottom-left and divided into \(3\times3\) regions corresponding to nine directional labels: top-left, top, top-right, left, center, right, bottom-left, bottom, and bottom-right.

\subsubsection{Unimodal Dataset}

We generated 5,000 paired language--spatial samples, with an 80:20 train--test split. Each instruction combined a task verb (e.g., \textit{search}, \textit{explore}), a directional description, optional degree modifiers (e.g., \textit{far}, \textit{slightly}), optional intensity modifiers (e.g., \textit{precisely}, \textit{broadly}), and conversational prefixes. The directional description determined the Gaussian center $(\mu_x,\mu_y)$, sampled within the corresponding grid region. Degree modifiers shifted the center by \(0.15\) units toward or away from the workspace center, while intensity modifiers controlled the Gaussian spread: narrow terms were sampled from \(0.02$--$0.05\) and broad terms from \(0.15$--$0.25\). Without an intensity modifier, the spread was sampled from either range. Optional modifiers and prefixes were randomly included.

\paragraph{LLM Expansion.}
To increase linguistic diversity, An LLM was used only during dataset construction to generate linguistic variants; it is not used during model inference. Gemini-3.5-flash-lite was used to generate three linguistic variants for each predefined command while preserving its associated spatial vector. This produced 20,000 paired samples using the same 80:20 train--test split.

\subsubsection{Bimodal Dataset}

A second synthetic dataset of 5000 samples was generated using the same procedure, but without degree modifiers or neutral precision, to evaluate multimodal spatial representations. Each sample was represented as a two-component Gaussian mixture with equal weights. Single-mode samples used identical components, making the mixture equivalent to a single Gaussian, while bimodal samples used distinct component centers and spreads. Spatial descriptions were combined using conjunctions such as \textit{and} and \textit{as well as}. Component spreads were sampled from narrow \((0.05$--$0.08)\) or broad \((0.15$--$0.25)\) ranges according to the corresponding intensity modifier. The dataset contained a 40:60 ratio of single- to bimodal samples.

\subsection{Training Objectives}

The model is trained using a weighted combination of spatial reconstruction, cross-modal translation, and contrastive alignment losses \cite{Tejwani2025},
\begin{equation}
\mathcal{L}_{\mathrm{total}}
=
\alpha\mathcal{L}_{\mathrm{recon}}
+
\beta\mathcal{L}_{\mathrm{trans}}
+
\gamma\mathcal{L}_{\mathrm{align}}.
\end{equation}

with $\alpha = 1, \beta = 2, \gamma = 1$ for unimodal Gaussian training and $\alpha = 10, \beta = 10, \gamma = 1$ for the bimodal case. These values were determined experimentally to balance the relative magnitudes of the individual loss terms and provide effective language-to-spatial translation. The larger bimodal weights compensate for the smaller reconstruction loss resulting from GMM rasterization, maintaining comparable influence during training.
All models were trained using Adam with a learning rate of \(5\times10^{-4}\), batch size 32 and 100 epochs.

\paragraph{Spatial Reconstruction}
The reconstruction loss preserves spatial information by requiring the spatial encoder--decoder pathway to recover the input distribution. For unimodal distributions, reconstruction is measured using KL divergence between the target and reconstructed Gaussians together with an MSE term for the mixture weight. For multimodal distributions, the target and reconstructed mixtures are rasterized onto a spatial grid and compared using KL divergence.

\paragraph{Cross-Modal Translation}
The translation loss trains the language-to-spatial pathway by comparing the distribution predicted from a language input with its paired target distribution. Unimodal models use the same distribution-specific losses as spatial reconstruction and multimodal distributions are compared with parameter-space MSE, with $E_S$ in the reconstruction formulation replaced by $E_L$.

\paragraph{Contrastive Alignment}
The alignment loss structures the shared latent space by bringing paired language--spatial representations together and separating non-corresponding pairs. We evaluate four alignment formulations: symmetric batch-all triplet loss adapted from \cite{Hermans2017} and applied bidirectionally; InfoNCE \cite{Oord2018} adapted to the language–spatial setting following the symmetric cross-modal formulation of \cite{Radford2021} and applied bidirectionally; margin-based contrastive loss \cite{Hadsell2006}; and a hybrid InfoNCE–margin objective,

\begin{equation}
\mathcal{L}_{\mathrm{align}}
=
w_I\mathcal{L}_{\mathrm{InfoNCE}}
+
w_M\mathcal{L}_{\mathrm{Margin}}.
\end{equation}

Each paired language--spatial sample forms a positive pair, while other samples in the batch provide negative pairs; alignment is applied bidirectionally between the two modalities. In contrastive alignment objectives that imposed a geometric constraint, the margin value, $m=2$, was selected empirically during preliminary experiments and subsequently fixed. The InfoNCE temperature, $\tau=0.07$, was similarly selected and fixed across all models.

\subsection{Language-Guided Ergodic Exploration}

The trained model converts a language command into the target distribution used by the ergodic controller, as illustrated in Figure \ref{fig:overview}. Given $\mathbf{l}$, the predicted spatial parameters are
\begin{equation}
\boldsymbol{\theta}
=
D_s(E_L(E_{\mathrm{SBERT}}(\mathbf{l}))).
\end{equation}
These parameters define the target distribution
\begin{equation}
\phi(\mathbf q;\boldsymbol{\theta})
=
\sum_{k=1}^{K}
w_k,
\mathcal{N}
\left(
\mathbf q;
\boldsymbol{\mu}_k,
\boldsymbol{\Sigma}_k
\right),
\end{equation}
where $\boldsymbol{\mu}_k=[\mu_{x,k},\mu_{y,k}]^\mathsf{T}$ and
$\boldsymbol{\Sigma}_k=\mathrm{diag}(\sigma_{x,k}^2,\sigma_{y,k}^2)$.

For the unimodal and bimodal cases, $K=1$ and $K=2$, respectively, with normalized mixture weights. The resulting distribution is provided directly to the ergodic controller from \cite{Mathew2011} as its target information distribution. In implementation, the workspace is discretized into a $100\times100$ grid and the controller uses $20\times20$ Fourier modes.

\section{Results}

\begin{table}[t]
\centering
\caption{Evaluation metrics.}
\label{tab:evaluation_metrics}
\renewcommand{\arraystretch}{1.05}
\begin{tabular}{lll}
\toprule
\textbf{Category} & \textbf{Metric} & \textbf{Purpose} \\
\midrule
Distribution & Mean error & Spatial localization \\
Distribution & Spread MAE & Spatial concentration \\
Distribution & Wasserstein & Distribution similarity \\
Distribution & KL divergence & Distribution divergence \\
Retrieval & Top-1 spatial retrieval & Latent correspondence \\
Alignment & Latent distance & Cross-modal alignment \\
\bottomrule
\end{tabular}
\end{table}
We evaluate the model's ability to translate natural language commands into spatial probability distributions using quantitative and qualitative measures of prediction accuracy and shared latent-space structure, summarized in Table \ref{tab:evaluation_metrics}.
We further demonstrate the end-to-end pipeline from semantic instruction to ergodic robot trajectory generation.
We then compare alternative contrastive alignment objectives to assess their effect on spatial distribution prediction. Finally, we investigate whether the learned representation extends from unimodal Gaussian distributions to compositional commands represented by bimodal Gaussian distributions.

\subsection{Single-Mode Target Specification}

\begin{table}[t]
    \centering
    \caption{Performance of the proposed framework with hybrid contrastive alignment ($w_I=1$, $w_M=1$) in predicting spatial distribution parameters and imposing latent-space constraints.}
    \label{tab:overall_eval}
    \small
    \setlength{\tabcolsep}{4pt}
    \renewcommand{\arraystretch}{1.15}
    \begin{tabularx}{\columnwidth}{@{}lXr@{}}
        \toprule
        \textbf{Evaluation} & \textbf{Measure} & \textbf{Value} \\
        \midrule

        \textbf{Distribution}
        & Mean Euclidean Distance
        & 0.1269 \\

        & $\sigma$ Mean Absolute Error (MAE)
        & 0.0598 \\

        & Wasserstein Distance
        & 0.1677 \\

        & KL Divergence
        & 2.8324 \\

        \midrule

        \textbf{Latent space}
        & Top-1 Retrieval within 10\% of mean
        &  47.6\\

        & Top-1 Retrieval within 10\% of spread
        &  23.3\\

        & Mean Positive Pair Distance
        & 0.6793 \\

        & Mean Negative Pair Distance ($m=2.0$)
        & 1.9527 \\

        \bottomrule
    \end{tabularx}
\end{table}

\begin{figure*}[t]
    \centering
    \includegraphics[width=\textwidth, trim = {0 0 0 0}, clip]{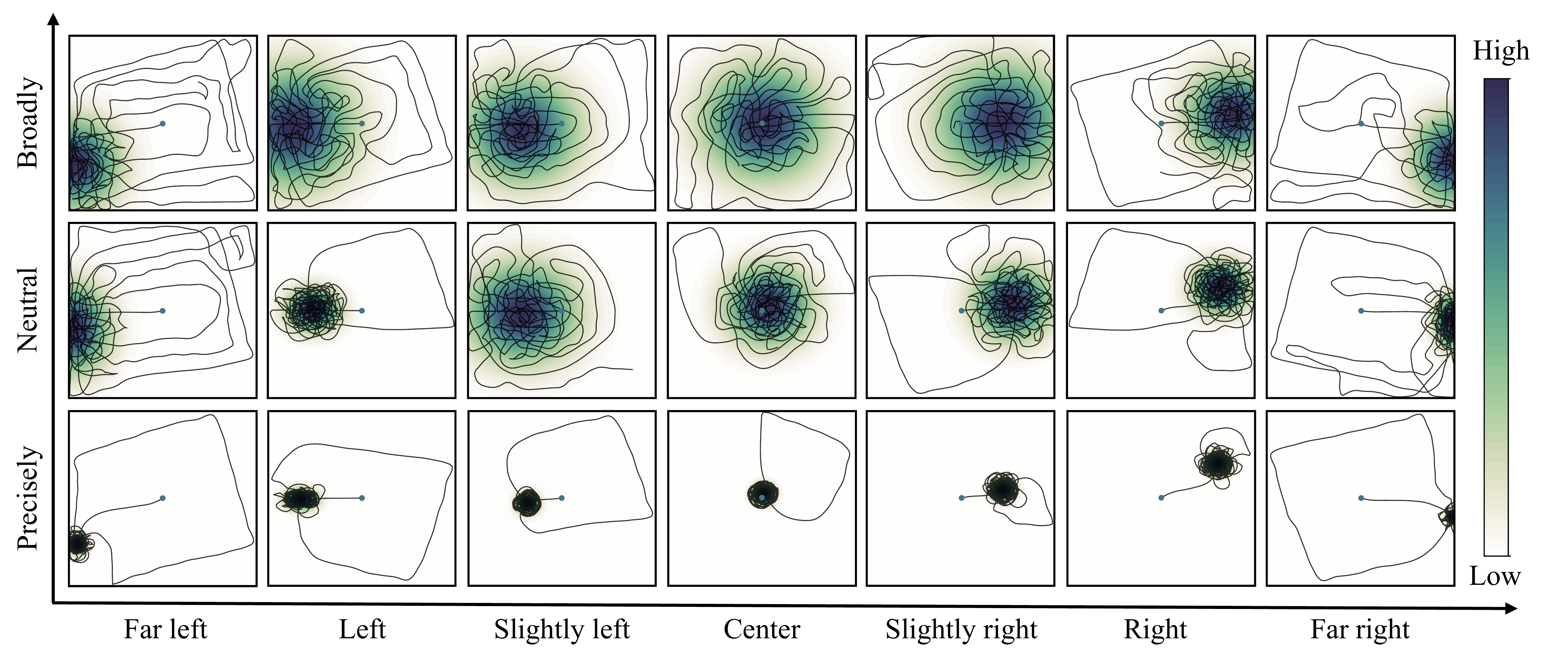}
    \caption{Language-conditioned spatial distributions and ergodic trajectories produced for commands varying in direction and search intensity, illustrating how direction and search modifiers affect the exploration location and extent.}
    \label{fig:distributions}
    \vspace{-5mm}
\end{figure*}

\paragraph{Accurate Language-to-Distribution Specification} Figure~\ref{fig:distributions} qualitatively demonstrates that the predicted spatial distributions capture both the directionality and search intensity specified by the language commands, consistent with the quantitative results in Table 1. The proposed framework achieves a mean Euclidean error of 0.1269 in the normalized workspace, indicating that predicted distribution centers generally align with their target regions. Spread estimation produced a mean absolute error (MAE) of 0.0598 over the target range of $0.02-0.25$ suggesting stronger performance in spatial localization than over precise spread recovery in the language-to-spatial mapping.

\paragraph{Linguistic Variation Consistency}

\begin{table}[t]
    \centering
    \caption{Predicted spatial distributions for linguistic variations of right-side commands. Values are mean $\pm$ standard deviation across trials. $\sigma$ is the averaged value of $\sigma_x$ and $\sigma_y$.}
    \label{tab:linguistic_variation}
    \small
    \setlength{\tabcolsep}{4pt}
    \renewcommand{\arraystretch}{1.15}
    \begin{tabular}{llrc}
        \toprule
        \textbf{Modifier} & \textbf{Prec.} & \textbf{$N$} &
        \textbf{$(\mu_x,\mu_y,\sigma)$} \\
        \midrule

        \multirow{3}{*}{Neutral}
        & Neutral & 120 &
        $(.793\!\pm\!.092,\,.490\!\pm\!.063,\,.141\!\pm\!.058)$ \\
        & Narrow & 70 &
        $(.793\!\pm\!.067,\,.509\!\pm\!.049,\,\mathbf{.055\!\pm\!.017})$ \\
        & Broad & 70 &
        $(.790\!\pm\!.077,\,.509\!\pm\!.049,\,\mathbf{.206\!\pm\!.025})$ \\

        \cmidrule(lr){1-4}

        \multirow{3}{*}{Far}
        & Neutral & 30 & $(\mathbf{.933\!\pm\!.045},\,.483\!\pm\!.162,\,.118\!\pm\!.068)$ \\ & Narrow & 8 & $(.928\!\pm\!.047,\,.611\!\pm\!.068,\,.034\!\pm\!.004)$ \\ & Broad & 8 & $(.903\!\pm\!.106,\,.494\!\pm\!.099,\,.200\!\pm\!.031)$ \\

        \cmidrule(lr){1-4}

        \multirow{3}{*}{Slightly}
        & Neutral & 30 & $(\mathbf{.654\!\pm\!.066},\,.506\!\pm\!.038,\,.115\!\pm\!.064)$ \\ & Narrow & 8 & $(.644\!\pm\!.043,\,.512\!\pm\!.044,\,.036\!\pm\!.003)$ \\ & Broad & 8 & $(.629\!\pm\!.051,\,.509\!\pm\!.065,\,.198\!\pm\!.035)$ \\

        \bottomrule
    \end{tabular}
    \vspace{-5mm}
\end{table}

To assess consistency across linguistic variation, the hybrid model ($w_I=1,w_S=1$) was trained and tested on the LLM-expanded dataset. Table~\ref{tab:linguistic_variation} reports the mean predicted distribution parameters for an example subset of commands referring to the right side of the workspace, grouped by positional and precision modifiers. For example, the right-neutral group includes linguistically varied expressions of the same underlying spatial intent, such as ``search to the right”, ``inspect the right zone”,``could you please check the right area?".

The predicted means shift consistently with the positional modifiers, with $\mu_x$ increasing from $0.654\pm0.066$ for slightly-right commands to $0.933\pm0.045$ for far-right commands, indicating that the model preserves the semantic effect of positional modifiers across varied command formulations rather than mapping all right-side commands to a common location. Similarly, the predicted spread varies with precision modifiers, with narrow and broad commands producing $\sigma=0.055\pm0.017$ and $0.206\pm0.025$, respectively. Compared with the baseline, the LLM-expanded dataset produces similar distributions with greater variability in the predicted means and spreads, while preserving the expected relationships between linguistic modifiers and distribution parameters. Variability in $\sigma$ is greatest for commands without explicit precision modifiers, reflecting greater ambiguity in the intended spread.

\paragraph{End-to-end Language-Guided Ergodic Exploration}
Fig.~\ref{fig:distributions} illustrates the full pipeline from natural-language instruction to ergodic trajectory generation. The trajectories adapt to the predicted distribution:``precise" commands produce concentrated exploration around the target region, while ``broad'' commands result in wider exploration across the workspace. These results demonstrate the direct integration of the learned language-to-distribution mapping with ergodic control for language-guided exploration.

\paragraph{Latent Representation Cross-modal Alignment}

\begin{figure}
     \centering
     \includegraphics[width=\linewidth]{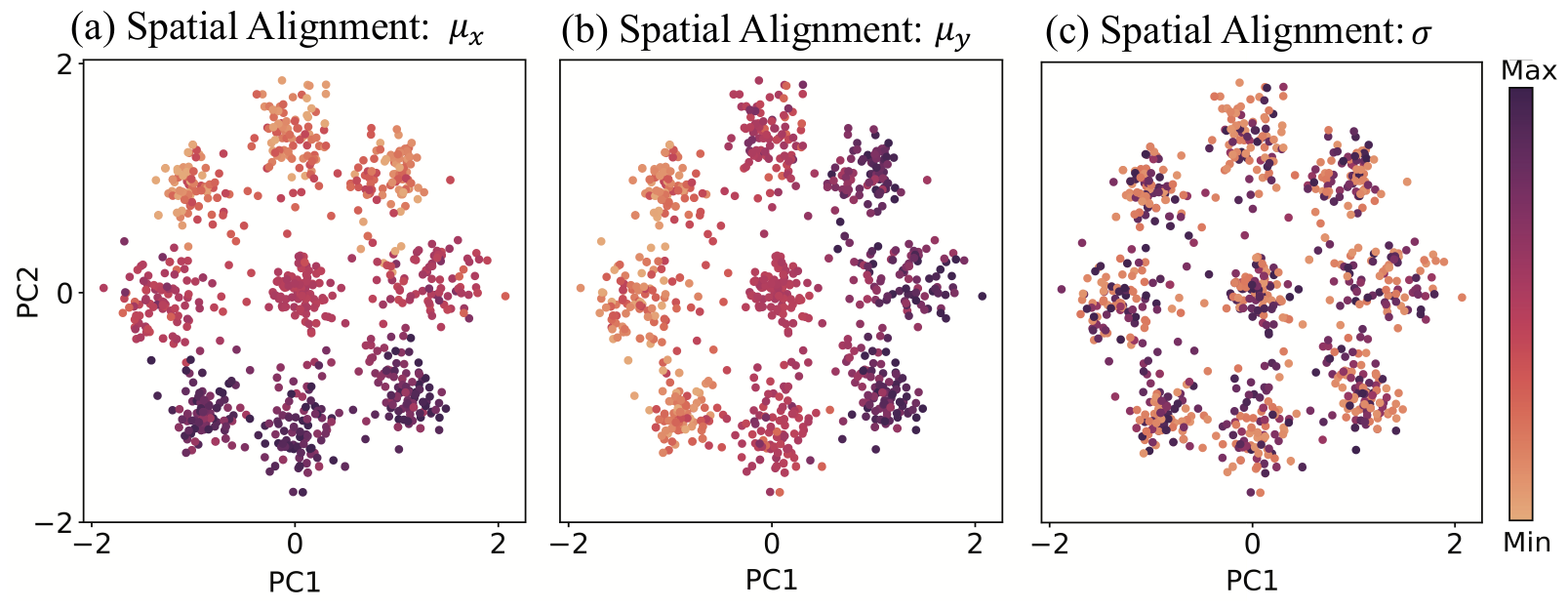}
        \caption{PCA visualization of the learned latent space and its spatial grounding. (a–b) Strong correlations between latent features and Gaussian center coordinates, with values ranging from 0 to 1, demonstrate that spatial structure is strongly encoded in the latent representation. (c) Gaussian $\sigma$ values, ranging from 0 to 0.25, are dispersed throughout the vector clusters with low correlation to the principle components.}
        \label{fig:PCA_colored}
        \vspace{-5mm}
\end{figure}

Beyond predictive accuracy, we analyze the learned latent space to assess how spatial semantics are represented.
For the hybrid model ($w_I = 1, w_S = 1$), which incorporates a geometric margin within the contrastive alignment objective, mean latent distances were 0.6793 and 1.9527 for positive and negative language--spatial pairs, respectively (Table~\ref{tab:overall_eval}). The latter approaches the imposed margin of 2, indicating that the intended separation between corresponding and non-corresponding representations was learned during training.

\begin{figure}[t]
    \centering
    \includegraphics[width=\linewidth]{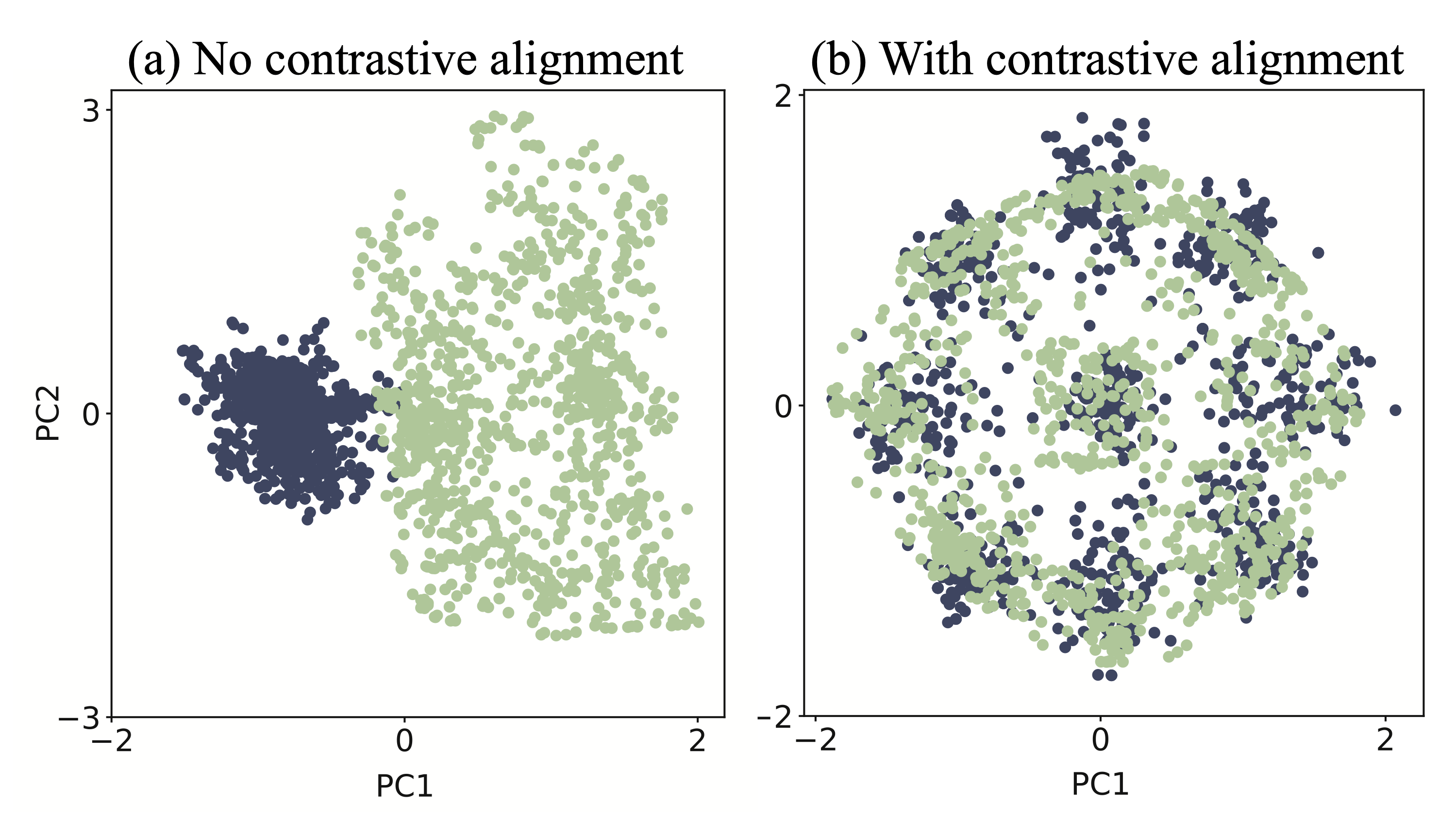}

    \caption{Principle Component Analysis (PCA) of language (blue) and spatial (green) latent vectors. (a) No contrastive alignment objective produces a disorganized latent space with no vector alignment (b) Introducing the contrastive objective ($w_I=1,w_M=1$) aligns corresponding language and spatial representations within the latent embedding space and arranges them into 9 distinct clusters}
    \label{fig: PCA_CA}
    \vspace{-8mm}
\end{figure}

Principal Component Analysis (PCA) of the language and spatial latent vectors shows that language vectors were grouped closely with their corresponding spatial pairs, forming 9 distinct clusters (Fig.~\ref{fig: PCA_CA}b). When language vectors were colored according to the predicted distribution means $\mu_x$ and $\mu_y$ (Figs.~\ref{fig:PCA_colored}a and~\ref{fig:PCA_colored}b), these clusters align with the nine defined workspace regions, indicating that spatial position is strongly encoded in the dominant latent-space structure. In contrast, coloring by distribution spread (Fig.~\ref{fig:PCA_colored}c) reveals variation within each spatial cluster, showing that different levels of spatial precision are retained within representations of the same workspace region.

\paragraph{Effect of KL Divergence on Spatial Reconstruction}

\begin{table}[t]
    \centering
    \caption{Comparison of spatial-parameter prediction performance for different reconstruction and translation loss formulations.}
    \label{tab:KL_div}
    \small
    \setlength{\tabcolsep}{3.5pt}
    \renewcommand{\arraystretch}{1.15}
    \begin{tabular}{@{}lrrrr@{}}
        \toprule
        \textbf{Loss} &
        \textbf{ED} &
        \textbf{MAE} &
        \textbf{WD} &
        \textbf{KLD} \\
        \midrule

        Triplet--MSE  & 0.1311 & 0.0533 & 0.1649 & $\mathbf{9.6681}$ \\
        Triplet--KLD  & 0.1305 & \textbf{0.0690} & 0.1773 &  1.7844 \\

        \cmidrule(lr){1-5}

        Margin--MSE   & 0.1332 & 0.0526 &  0.1678 &  8.4197 \\
        Margin--KLD   & 0.1291 & \textbf{0.0665} & 0.1752 &  2.0198 \\

        \cmidrule(lr){1-5}

        InfoNCE--MSE & 0.1339 & 0.0525 & 0.1689  &  $\mathbf{5.3843}$ \\
        InfoNCE--KLD & 0.1281 & 0.0608 & 0.1699 &  2.9204 \\

        \cmidrule(lr){1-5}

        Hybrid--MSE   & 0.1295 & 0.0525 &  0.1642 &  $\mathbf{5.6411}$ \\
        Hybrid--KLD   & 0.1269 & 0.0598 & 0.1677 &  2.8324 \\

        \bottomrule
    \end{tabular}
    \vspace{-5mm}
\end{table}

Table~\ref{tab:KL_div} compares the effects of using MSE versus KL divergence for the spatial reconstruction and translation losses. When trained with MSE, Euclidean distance error, MAE, and Wasserstein distance were comparable across models, with the exception of the triplet margin approach, which produced higher MAE and Wasserstein values. The models differed more substantially in KL divergence, with the InfoNCE--MSE and Hybrid--MSE approaches achieving the lowest values and Triplet--MSE the highest.

Incorporating KL divergence directly into the training objective reduced KL divergence to a similar range across all models and slightly improved the Euclidean distance error. However, this also substantially increased the error in predicted spread, particularly for the margin and triplet models (Table~\ref{tab:KL_div}). Examination of the resulting distributions showed that KL-based training produced broader distributions that more fully encompassed the target region. Although these distributions deviate further from the target spread, broader coverage may benefit exploration, where underestimating a target region risks leaving relevant areas unexplored. These results highlight a trade-off between accurately reproducing the target distribution and generating distributions that support more robust exploration coverage.

\begin{table*}[t]
    \centering
    \caption{Distribution accuracy and latent space retrieval and alignment performance across contrastive alignment configurations. $w_I$ and $w_M$ denote the weights of the similarity- and margin-based loss terms, respectively. Top-1 retrieval accuracy is evaluated using a 10\% tolerance for the predicted mean and spread.}
    \label{tab:CA_ablation}
    \renewcommand{\arraystretch}{1.15}
    \setlength{\tabcolsep}{6pt}
    \begin{tabular}{cc rr cccc cc cc}
        \toprule
        \multicolumn{2}{c}{\textbf{Loss Weights}}
        & \multicolumn{2}{c}{\textbf{Loss Contribution (\%)}}
        & \multicolumn{4}{c}{\textbf{Distribution Accuracy}}
        & \multicolumn{2}{c}{\textbf{Top-1 Retrieval (\%)}}
        & \multicolumn{2}{c}{\textbf{Latent Vector Distances}}
        \\

        \cmidrule(lr){1-2}
        \cmidrule(lr){3-4}
        \cmidrule(lr){5-8}
        \cmidrule(lr){9-10}
        \cmidrule(lr){11-12}

        $w_I$ & $w_M$
        & $w_I$ & $w_M$
        & \textbf{ED}
        & \textbf{MAE}
        & \textbf{WD}
        & \textbf{KLD}
        & \textbf{Mean ($\mu$)}
        & \textbf{Spread ($\sigma$)}
        & \textbf{Positive pairs}
        & \textbf{Negative pairs}
        \\
        \midrule

        0   & 0 &   0.00 &   0.00
        & 0.1265 & 0.0649 & 0.1718 & 2.1958
        & \textbf{16.9} & \textbf{15.0} & 2.0801 & 2.3902\\

        1   & 0 & 100.00 &   0.00
        & 0.1281 & \textbf{0.0608} & \textbf{0.1699} & 2.9204
        & 44.5 & 25.3 & 0.5095 & 0.9883\\

        1   & 1 &  76.99 &  23.01
        & 0.1269 & \textbf{0.0598} & \textbf{0.1677} & 2.8324
        & 47.6 & 23.3 & 0.6793 & 1.9527\\

        0.3 & 1 &  51.86 &  48.14
        & 0.1269 & 0.0748 & 0.1814 & 2.0063
        & 46.9 & 22.3 & 0.6689 & 2.0062\\

        0.1 & 1 &  27.77 &  72.23
        & 0.1263 & 0.0723 & 0.1787 & \textbf{1.9149}
        & 45.6 & 21.9 & 0.6576 & 2.0643\\

        0   & 1 &   0.00 & 100.00
        & 0.1291 & 0.0665 & 0.1752 & 2.0198
        & 43.3 & 21.7 & 0.6326 & 2.1067 \\

        \bottomrule
    \end{tabular}
    \vspace{-5mm}
\end{table*}

\paragraph{Contrastive Loss Aligns Latent Representation}
We conducted an ablation on the contrastive alignment loss to investigate its relative contribution to distribution accuracy and latent vector alignment. Comparison of the PCA projections with and without contrastive alignment (Fig.~\ref{fig: PCA_CA}) showed that the alignment objective substantially altered the latent representation, bringing corresponding language-spatial vectors closer together and organizing them by spatial region. This demonstrates that, although the reconstruction and translation objectives can learn the language-to-spatial mapping, the contrastive objective substantially improves organization of the shared latent space.

Despite this, the addition of a contrastive alignment objective produced a relatively small variation in distribution-level accuracy. Across the tested approaches, average Euclidean distance to the target distribution center was comparable, ranging from 0.1263 to 0.1294 (Table \ref{tab:CA_ablation}). In contrast, spread estimation was more sensitive to the choice of alignment loss. The InfoNCE-only model and the hybrid model with the highest InfoNCE weighting produced the lowest spread errors, while the remaining approaches performed worse than the no-alignment baseline. These two models also achieved the lowest Wasserstein distances, indicating that their predicted distributions closely matched the target distributions in both center and spread.

Top-1 retrieval provides a further diagnostic of latent-space alignment. The model without a contrastive alignment objective achieved 16.9\% and 15\% retrieval within a 10\% tolerance for mean and spread respectively, compared with the improved 44.5--46.9\% and 21.9--25.3\% across models with contrastive alignment (Table\ref{tab:CA_ablation}). In general, models with a higher InfoNCE weighting performed better. However, retrieval is not a direct measure of spatial prediction accuracy, as the dataset randomly samples spatial parameters within each semantic range, meaning that multiple spatial distributions can validly represent the same instruction. Further analysis of the latent space shows that increasing the geometric margin weighting reduced the distance between positive language--spatial pairs and increased the separation of negative pairs toward the imposed margin of 2 (Table\ref{tab:CA_ablation}). Models without geometric contrastive alignment did not separate positive and negative pairs, resulting in similar pairwise distances. This demonstrates that the geometric constraints imposed in margin-based approaches affected latent space alignment significantly.

KL divergence showed a different trend, with greater weighting of the margin-based objective generally producing lower values. The $w_I=0.1$, $w_M=1$ InfoNCE--margin hybrid achieved a KL divergence of 1.9149. In contrast, those with higher InfoNCE loss weightings produced higher KL divergence. This difference may be due to the differing geometric objectives imposed by the two alignment methods: InfoNCE-based loss uses cosine similarity to encourage corresponding language and spatial vectors to share directions while margin-based objectives explicitly constrain their distances within the latent space. The stronger spread accuracy of InfoNCE-based models and lower KL divergence of margin-based models therefore indicate a trade-off between preserving individual spatial parameters and matching the overall target distribution.

The preceding results demonstrate that the framework reliably learns unimodal language-to-spatial mappings. To evaluate its generalizability, we next extend the framework to commands specifying multiple spatial targets.

\subsection{Extension to Multimodal Language-to-Search Specifications}
\begin{figure}
    \centering
    \includegraphics[width=0.8\linewidth]{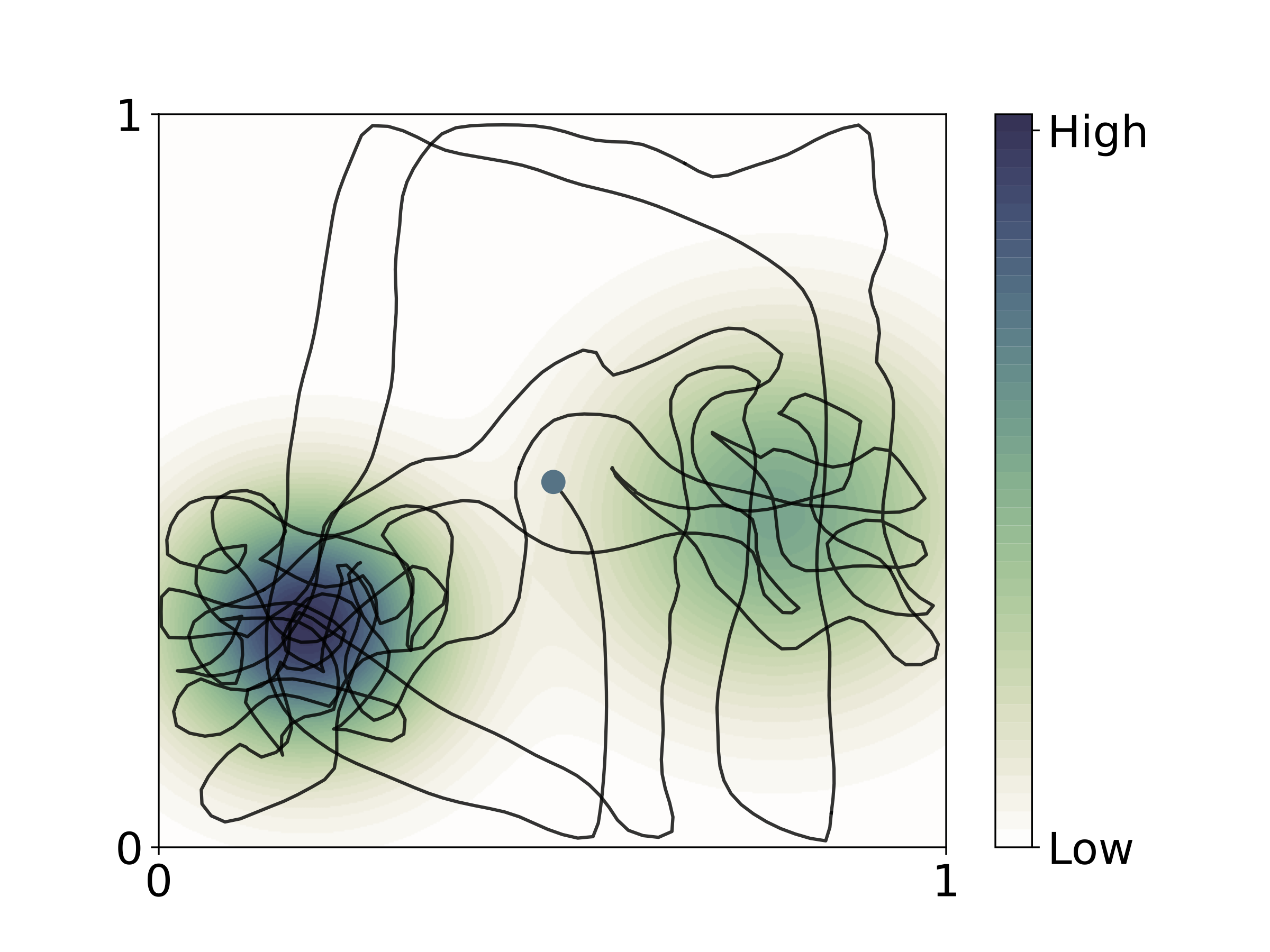}
    \caption{Bimodal Spatial Distribution generated from single instruction "Search the bottom-left precisely and the right generally", illustrating ability of learned latent representation to encode multiple spatial targets and produce distinct regions of interest for search within the statespace.}
    \label{fig:bimodal-search}
    \vspace{-5mm}
\end{figure}

We extended the framework to bimodal spatial distributions by adding a second Gaussian component to the spatial vector and generating a multimodal dataset. Without further architectural modifications, the model retained the behavior observed for unimodal commands while learning to represent multiple spatial modes. The predicted component locations and spreads varied with their relative mixture weights (Fig.~\ref{fig:bimodal-search}), indicating that the components were learned as a combined Gaussian mixture rather than as two independent distributions. This enables multimodal commands to specify multiple target locations through their means, exploration extent through their spreads, and relative importance through their mixture weights.
These results provide an initial demonstration that the framework can be extended to multimodal spatial commands, although evaluation on a larger and more diverse command set is needed to establish the generality and reliability of this behavior.

\section{Conclusions}
This paper presented a framework for translating natural language search commands into spatial target distributions for language-guided ergodic exploration. The proposed model accurately predicted target locations, and integration with an ergodic controller confirmed that the predicted distributions can directly guide exploration behavior, with search precision reflected in trajectory concentration.

Ablation studies revealed a trade-off between distributional accuracy and exploration robustness: training with KL divergence produced broader predicted distributions that, despite deviating further from the target spread, may better support thorough exploration coverage. Evaluation measures were only minimally affected by the inclusion of a contrastive alignment loss, indicating that the language-to-spatial mapping can be learned largely from the reconstruction and translation objectives alone. However, the alignment loss substantially shaped the structure of the shared latent space, and different alignment objectives produced competing effects on spread discrimination, latent retrieval, alignment, and distribution reconstruction—highlighting that the choice of alignment objective should consider latent space structure as well as distribution-level accuracy.

Finally, we showed that the framework extends to bimodal spatial distributions with minimal architectural modification, with the model learning multiple spatial targets as a combined Gaussian mixture rather than independent components. This provides an initial indication of generality to multi-target commands, though further evaluation across a larger, more diverse command set is needed to confirm this behavior.
Future work will focus on validating the framework on physical robotic platforms and extending the multimodal representation to a broader range of linguistic constructs.

\section*{Acknowledgements}
We acknowledge the use of Claude and ChatGPT to assist with grammar and text editing and to support code development for figure generation.

\bibliographystyle{plain}
\bibliography{references}

\end{document}